\documentclass[letterpaper]{article} 
\usepackage[preprint]{aaai2027}   
\usepackage[hyphens]{url}  
\usepackage{graphicx} 
\usepackage{natbib}  
\usepackage{caption} 
\usepackage[most]{tcolorbox}
\definecolor{promptbg}{RGB}{247,247,247}
\definecolor{promptframe}{RGB}{200,200,200}

\newtcolorbox{promptbox}{
    colback=promptbg,
    colframe=promptframe,
    boxrule=0.5pt,
    arc=1.5pt,
    left=5pt,
    right=5pt,
    top=4pt,
    bottom=4pt,
    before skip=5pt,
    after skip=5pt
}
\newcommand{\role}[1]{%
    \textsf{\footnotesize\bfseries #1}%
}
\usepackage{algorithm}
\usepackage{algorithmic}
\usepackage{colortbl}
\usepackage{makecell}
\definecolor{mygray}{gray}{.9}
\definecolor{myblue}{rgb}{0.9, 0.9, 1}
\usepackage{svg}
\usepackage{booktabs}
\usepackage{marvosym}
\usepackage{pifont}
\newcommand{\cmark}{\ding{51}}

\definecolor{cvprblue}{rgb}{0.21,0.49,0.74}
\usepackage{amsmath,graphicx}
\usepackage{booktabs}
\usepackage{multirow}
\usepackage{amsfonts}
\usepackage{newfloat}
\usepackage{listings}
\usepackage{newfloat}
\usepackage{listings}
\DeclareCaptionStyle{ruled}{labelfont=normalfont,labelsep=colon,strut=off} 
\floatstyle{ruled}
\newfloat{listing}{tb}{lst}{}
\floatname{listing}{Listing}

\usepackage{booktabs}

\title{ViPDA: Harness Pre-trained Visual Priors with Dual-Path Adaptation \\ for Improved VLM Industrial Anomaly Detection}
\author{
    Guangpin Tao\textsuperscript{\rm 1}, Kangxin Yin\textsuperscript{\rm 1}, Shirong Zou\textsuperscript{\rm 2}, Yixuan Wang\textsuperscript{\rm 2}, Tong Lu\textsuperscript{\rm 1}\thanks{Corresponding authors.}, Ying Tai\textsuperscript{\rm 1}\footnotemark[1]
}
\affiliations{
    \textsuperscript{\rm 1}State Key Laboratory for Novel Software Technology, Nanjing University\\

    \textsuperscript{\rm 2}Guangzhou Power Supply Bureau, Guangdong Power Grid Co., Ltd.\\
    tgpin@smail.nju.edu.cn, yinkangxin@163.com, \\ \{zousr,wangyixuan\}@guangzhou.csg.cn, \{lutong, yingtai\}@nju.edu.cn

}

\begin{document}

\maketitle

\begin{abstract}
Vision-language models (VLMs) show great potential for industrial anomaly detection, yet anomaly cues can become less accessible in intermediate multimodal representations, a phenomenon we term visual anomaly-prior dilution. To address this issue, we propose ViPDA, a parameter-efficient framework that explicitly extracts and routes anomaly visual priors within frozen VLMs. ViPDA derives reference-conditioned visual differences between query images and normal references, and aggregates them into compact anomaly queries via the Visual Anomaly Retriever (VAR). These priors are delivered through two complementary pathways: Visual Prefix Reasoning (VPR), which injects anomaly cues into selected language-decoder layers for anomaly-aware reasoning, and Visual Residual Decision (VRD), which calibrates answer logits based on visual--option compatibility. We optimize only the lightweight routing modules and keep the VLM backbone frozen.
Experiments on MMAD and AnomalyCoT with $10$ representative VLMs demonstrate the effectiveness and generality of ViPDA. With an average of $0.682$M trainable parameters, ViPDA improves average accuracy over baselines across in-domain, cross-domain, and cross-benchmark settings. These results demonstrate that explicitly preserving and routing anomaly visual priors provides an effective paradigm for adapting pretrained VLMs to industrial anomaly detection. 
\end{abstract}

\begin{links}
    \link{Code}{https://github.com/guangpintao/ViPDA}
\end{links}
\begin{figure}[t]
\begin{center}
\includegraphics[width=0.9\linewidth]{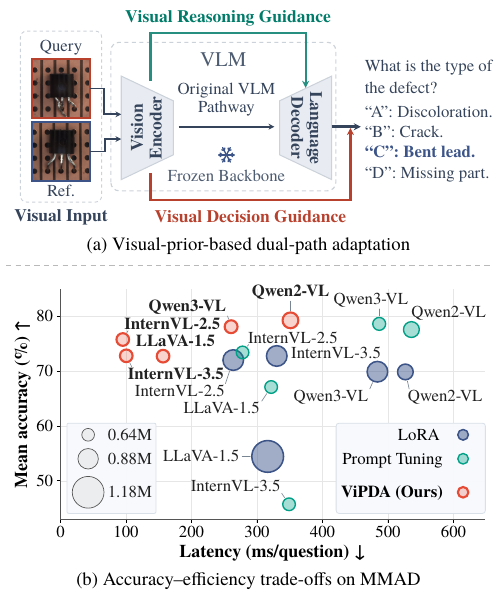}
\end{center}
   \caption{
Visual-prior-guided dual-path routing for effective and efficient  VLM adaptation in anomaly detection.
\textit{(a)} ViPDA routes visual priors to reasoning and decision while freezing the VLM backbone.
\textit{(b)} ViPDA balances mean detection and classification accuracy (\%) on in-domain MMAD, inference latency, and trainable parameters.}
   \label{fig:cover}
\end{figure}
\begin{figure}[t]
\centering
\includegraphics[width=\linewidth]{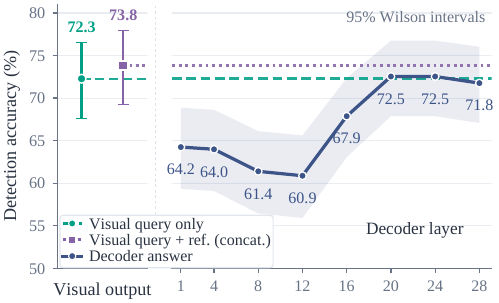}
\caption{Visual anomaly priors from the frozen VLM's vision encoder become less accessible in intermediate decoder representations.
Linear probes on frozen Qwen2.5-VL-7B (MMAD) reveal anomaly cues in visual features, motivating explicit visual-prior routing to reasoning and decisions.}
\label{fig:evidence}
\end{figure}
\section{Introduction}
Vision-language models (VLMs)~\cite{chen2023internvl,zhu2025internvl3,Qwen2VL,Qwen-VL} extend industrial anomaly detection (AD) beyond binary recognition to classification, localization, description, and reasoning. MMAD~\cite{jiangmmad} and AnomalyCoT~\cite{chenganomalycot} evaluate these capabilities through multiple-choice question (MCQ) answering, where the language decoder's option-token logits determine predictions. Industrial anomalies are often small, localized, and low-contrast; reliable predictions therefore require sparse anomaly cues to remain accessible throughout reasoning and answer selection.

Dominant normal features and object semantics may dilute weak anomaly responses before they reach the final option logits. We term this \emph{visual anomaly-prior dilution}. Language-side adaptation offers limited control over this process: chain-of-thought prompting~\cite{wei2022chain} reorganizes accessible information, while LoRA adapts generic representations without explicitly isolating anomaly cues or controlling their influence on answer options. Retrieval augmentation~\cite{lewis2020retrieval} adds external knowledge, whose value for anomaly detection depends on preserving query-specific visual cues. This motivates a central question: \emph{Can we explicitly route latent visual anomaly priors to improve both reasoning and option decisions in frozen VLMs?}

Our insight is to extract anomaly priors from frozen visual features through normal-reference comparison and explicitly guide their contributions to reasoning and decisions. We propose ViPDA, a parameter-efficient \textbf{Vi}sual-\textbf{P}rior-Guided \textbf{D}ual-Path \textbf{A}daptation framework. Figure~\ref{fig:cover} illustrates this dual-path design and its accuracy--efficiency trade-off. Linear probes in Figure~\ref{fig:evidence} reveal useful anomaly information in frozen visual features, motivating lightweight visual-prior routing. Specifically, ViPDA uses a Visual Anomaly Retriever (VAR) to contrast frozen query and normal-reference features, suppressing shared normal semantics and aggregating their differences into compact anomaly queries. Visual Prefix Reasoning (VPR) injects these queries into selected decoder layers to guide multimodal reasoning. In parallel, Visual Residual Decision (VRD) matches the visual priors with candidate-option representations to calibrate the original answer logits. Together, these pathways couple reasoning-level guidance with option-level visual correction. Only lightweight routing modules are trained under answer supervision, while the VLM backbone remains frozen.

Our contributions are summarized as follows:
\begin{itemize}
    \item We characterize visual anomaly-prior dilution as a limitation of VLM-based AD and formulate adaptation around explicit visual anomaly-prior routing.
    \item We develop VAR, VPR, and VRD to extract reference-conditioned anomaly queries and guide decoder reasoning and option decisions within frozen VLMs.
    \item Across 10 VLMs on MMAD and AnomalyCoT, ViPDA improves mean accuracy over LoRA and Prompt Tuning across in/cross-domain and cross-benchmark settings, with equal or fewer trainable parameters on average.
\end{itemize}

\begin{figure*}[t]
\begin{center}
\includegraphics[width=0.95\linewidth]{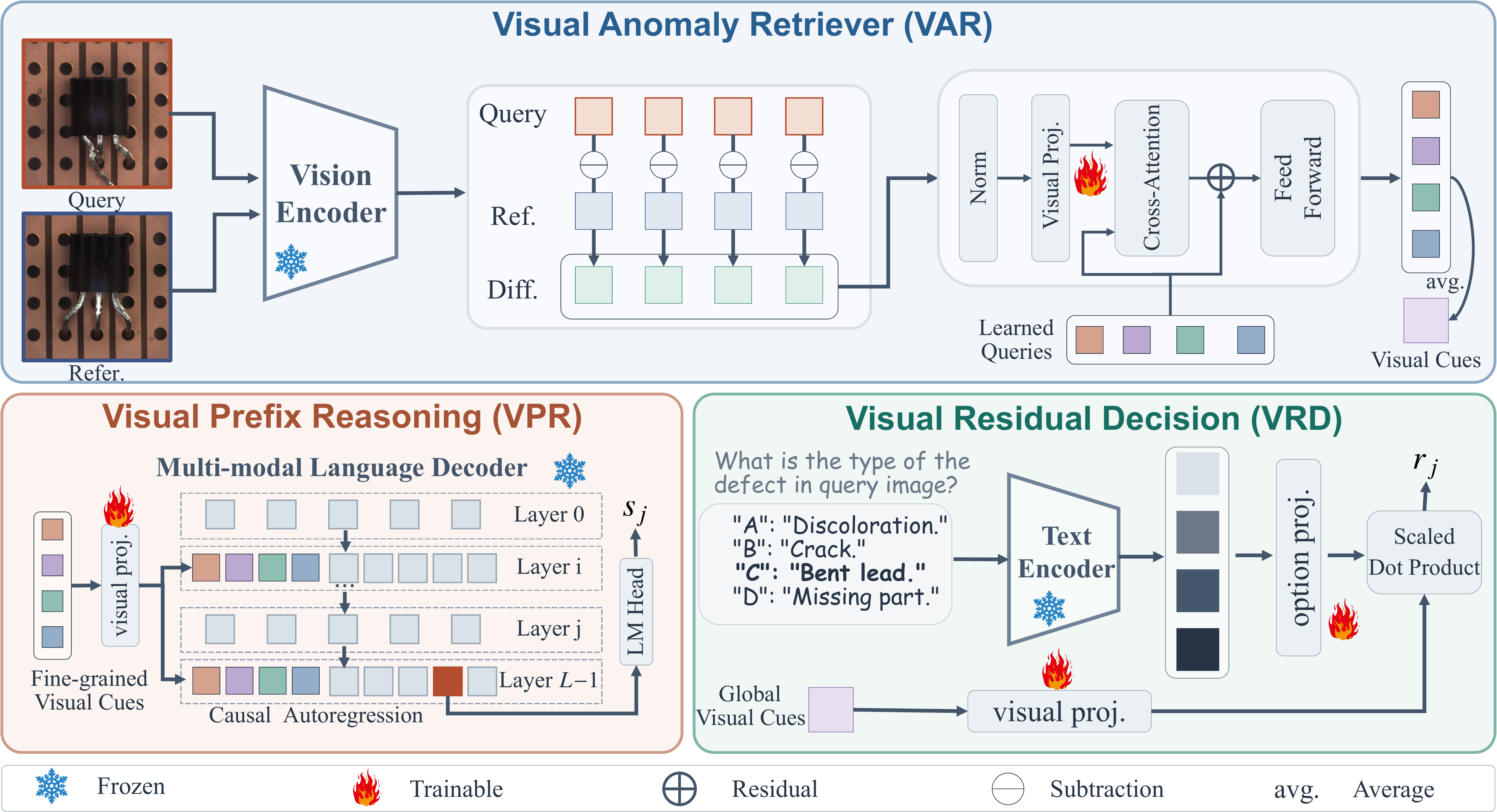}
\end{center}
   \caption{
Overview of the proposed ViPDA framework. The Visual Anomaly Retriever (VAR) employs learned queries to extract discriminative anomaly cues from the query image with respect to the reference normal image. The Visual Prefix Reasoning (VPR) injects fine-grained visual cues as visual prefixes into the causal autoregressive sequence of the multimodal language decoder, allowing visual priors to participate in the reasoning process. The Visual Residual Decision (VRD) computes a logit residual by matching the global visual cue with frozen option embeddings. }
   \label{fig:overview}
\end{figure*}
\section{Related Work} 
\label{sec:format}
Traditional industrial anomaly detection (AD) methods typically model the distribution of normal samples and identify anomalies according to their deviations from learned normal patterns. Existing anomaly detection methods can generally be categorized into feature embedding-based methods~\cite{roth2022towards,liu2023simplenet,defard2021padim,deng2022anomaly}, reconstruction-based methods~\cite{zavrtanik2021draem,he2024diffusion,guo2025dinomaly}, and anomaly synthesis-based methods~\cite{li2021cutpaste,zhang2024realnet,hu2024anomalydiffusion}. More recent studies have extended this paradigm toward Generalist Anomaly Detection (GAD)~\cite{jeong2023winclip,zhouanomalyclip,zhu2024toward,yao2024resad,tao2026univad} and VLM-based anomaly detection~\cite{chao2025anomalyr1,li2026iad,li2025towards,xu2024customizing,zhang2026adseeker}, aiming to support diverse tasks beyond binary anomaly recognition. Benchmarks such as AnomalyCoT~\cite{chenganomalycot} and MMAD~\cite{jiangmmad} assess these capabilities in the form of multiple-choice questions (MCQs), covering various aspects of anomaly detection, including anomaly discrimination, classification, localization, description, and causal analysis. Existing VLM adaptation methods typically rely on parameter-efficient tuning strategies, including visual adapters~\cite{gao2023clipadapter,zhang2022tipadapter}, soft prompt optimization~\cite{lester2021prompt,li2021prefix,zhou2022coop,zhou2022cocoop}, and low-rank adaptation techniques such as LoRA~\cite{hu2022lora}. Meanwhile, cross-modal alignment approaches introduce additional projection or alignment modules to bridge frozen visual encoders and language models~\cite{li2023blip2,liu2023llava}. However, existing methods mainly perform module-wise adaptation, leaving the cross-module exploitation of anomaly-sensitive visual cues underexplored in VLM-based anomaly detection.
\section{Methodology} 
\subsection{Preliminaries}
A vision-language model (VLM) typically consists of a visual encoder
$\mathcal{E}_{v}$, a vision-to-language projector $\mathcal{P}_{v}$, and a
language decoder $\mathcal{D}_{l}$. Given visual inputs and a textual prompt,
the visual encoder extracts image tokens, which are mapped into the language
embedding space by $\mathcal{P}_{v}$. The projected visual tokens are then
combined with the text-token embeddings $\mathbf{X}$ and processed by the
language decoder:
\begin{equation}
    \mathbf{H}
    =
    \mathcal{D}_{l}
    \left(
        [\mathbf{V};\mathbf{X}]
    \right),
    \qquad
    \mathbf{H}\in\mathbb{R}^{T_l\times d_h},
\end{equation}
where $\mathbf{V}$ denotes the projected visual tokens, $T_l$ is the
multimodal sequence length, and $d_h$ is the hidden dimension.

For visual anomaly detection, the prompt contains a task-specific question
and candidates $\mathcal{C}=\{c_1,\ldots,c_K\}$. Let
$\mathcal{I}\subseteq\{1,\ldots,K\}$ index the valid options, and let $y_j$
be the answer-letter token ID for $c_j$. The original VLM scores option $j$
using its answer-prediction state $\mathbf{h}_{\mathrm{ans}}^{\mathrm{base}}\in\mathbb{R}^{d_h}$:
\begin{equation}
    s_j^{\mathrm{base}}
    =
    \mathbf{w}_{y_j}^{\top}\mathbf{h}_{\mathrm{ans}}^{\mathrm{base}}+b_{y_j},
\end{equation}
where $\mathbf{w}_{y_j}$ and $b_{y_j}$ are the frozen LM-head parameters for token $y_j$. The option probabilities and predicted index are
\begin{equation}
    p(c_j)
    =
    \frac{\exp(s_j^{\mathrm{base}})}
    {\sum_{i\in\mathcal{I}}\exp(s_i^{\mathrm{base}})},
    \qquad
    \hat{j}=\arg\max_{i\in\mathcal{I}}p(c_i).
\end{equation}
The predicted answer is $\hat{c}=c_{\hat{j}}$.
\subsection{Overview} 
As shown in Figure~\ref{fig:overview}, ViPDA consists of three parts: Visual Anomaly Retriever (VAR), Visual Prefix Reasoning (VPR), and Visual Residual Decision (VRD). We detail them below.
\subsection{Visual Anomaly Retriever}

Given a query image $I^{q}$ and its normal reference image $I^{r}$, VAR first
employs the frozen visual encoder $\mathcal{E}_{v}$ of the pretrained VLM to
extract their visual token representations:
\begin{equation}
    \mathbf{F}^{q}=\mathcal{E}_{v}(I^{q}), \qquad
    \mathbf{F}^{r}=\mathcal{E}_{v}(I^{r}),
    \qquad
    \mathbf{F}^{q},\mathbf{F}^{r}\in\mathbb{R}^{T_v\times d_v},
\end{equation}
where $T_v$ and $d_v$ denote the number and dimension of visual tokens,
respectively. Normal references provide visual patterns against which query features can be compared. Following~\citet{yao2024resad} and~\citet{zhu2024toward}, we construct the token-level difference as the source of anomaly priors:
\begin{equation}
    \mathbf{F}^{d}
    =
        \mathbf{F}^{q} - \mathbf{F}^{r}.
    \label{eq:visual_difference}
\end{equation}

To extract compact and adaptive anomaly representations from
$\mathbf{F}^{d}$, we introduce a lightweight Q-former~\cite{li2023blip2}, which first projects $\mathbf{F}^{d}$ into a low-dimensional space:
\begin{equation}
    \mathbf{Z}
    =
    \operatorname{LN}(\mathbf{F}^{d})\mathbf{W}_{v}^{\top},
    \qquad
    \mathbf{Z} \in \mathbb{R}^{T_v \times d_q},
    \label{eq:visual_projection}
\end{equation}
where $\mathbf{W}_{v} \in \mathbb{R}^{d_q \times d_v}$ is a learnable
projection and $d_q \ll d_v$. We initialize $N_q$ learnable queries
$\mathbf{Q}^{(0)} \in \mathbb{R}^{N_q \times d_q}$. At the $l$-th
Q-former layer, the queries cross-attend to $\mathbf{Z}$:
\begin{align}
    \widehat{\mathbf{Q}}^{(l)}
    &=
    \mathbf{Q}^{(l-1)}
    +
    \operatorname{MHA}
    \left(
        \operatorname{LN}_{q}(\mathbf{Q}^{(l-1)}),
        \operatorname{LN}_{kv}(\mathbf{Z}),
        \operatorname{LN}_{kv}(\mathbf{Z})
    \right), \\
    \mathbf{Q}^{(l)}
    &=
    \widehat{\mathbf{Q}}^{(l)}
    +
    \operatorname{FFN}
    \left(
        \operatorname{LN}_{f}
        (\widehat{\mathbf{Q}}^{(l)})
    \right).
\end{align}
The final anomaly queries are obtained as
\begin{equation}
    \mathbf{A}
    =
    \operatorname{LN}_{o}
    \left(
        \mathbf{Q}^{(L_q)}
    \right)
    \in \mathbb{R}^{N_q \times d_q},
    \label{eq:anomaly_queries}
\end{equation}
where $L_q$ is the number of lightweight Q-former layers. 

The extracted anomaly queries $\mathbf{A}$ are subsequently shared by
Visual Prefix Reasoning and the Visual Residual Decision modules,
providing a common visual representation for reasoning-level prediction
and decision-level integration.
\subsection{Visual Prefix Reasoning}
Visual Prefix Reasoning (VPR) makes the anomaly queries retrieved by VAR accessible to intermediate decoder representations. These reference-conditioned queries summarize deviations from normal appearance, providing visual evidence for interpreting the question and candidate answers. We first project the VAR output into the language-model hidden space:
\begin{equation}
    \mathbf{P}
    =
    \operatorname{LN}_{p}(\mathbf{A})\mathbf{W}_{p}^{\top},
    \qquad
    \mathbf{P}
    \in
    \mathbb{R}^{N_q \times d_h},
    \label{eq:prefix_projection}
\end{equation}
where $\mathbf{W}_{p}\in\mathbb{R}^{d_h\times d_q}$ is the trainable
prefix projector, shared across injection layers. The resulting prefixes depend on each query--reference pair, conditioning the decoder on the visual evidence of the current sample without adding layer-specific projectors.
Let the language decoder contain $L$ Transformer layers. We reserve $N_q$
prefix positions at the beginning of the token sequence and replace
their hidden states with $\mathbf{P}$ before each selected decoder layer $l_{\mathrm{inj}}$
used for visual reasoning guidance:
\begin{equation}
    \widetilde{\mathbf{H}}^{(l_{\mathrm{inj}})}
    =
    \left[
        \mathbf{P};
        \mathbf{H}^{(l_{\mathrm{inj}})}_{N_q+1:}
    \right].
    \label{eq:prefix_injection}
\end{equation}
The non-prefix states retain their computation graph at every injection point, preserving gradient paths through earlier prefix injections. During VPR training, VAR and VRD are frozen, and answer-loss gradients propagate through the frozen decoder to the shared prefix projector. Frozen visual features are detached before entering VAR. Replacing the reserved states at selected layers reintroduces anomaly cues as decoder representations evolve. Because the prefixes precede the image and text tokens, subsequent question- and answer-related representations can attend to them under causal self-attention.
Let $\mathbf{h}_{\mathrm{ans}}^{\mathrm{VPR}}\in\mathbb{R}^{d_h}$ denote the final
answer-prediction state after prefix injection. Using the same frozen LM head,
the adapted option logit is:
\begin{equation}
    s_{j}
    =
    \mathbf{w}_{y_j}^{\top}\mathbf{h}_{\mathrm{ans}}^{\mathrm{VPR}}+b_{y_j}.
    \label{eq:vrp_logit}
\end{equation}
VPR modifies the option logits through visual-prefix injection while keeping the LM head frozen. Relative to the original option logit $s_j^{\mathrm{base}}$, the VPR-induced change is:
\begin{equation}
r_j^{\mathrm{VPR}}
=
s_j - s_j^{\mathrm{base}}.
\end{equation}
This difference describes VPR's effect on option scores. The adapted logits $s_j$ are computed directly in a single forward pass of the prefix-conditioned VLM.

\subsection{Visual Residual Decision}
VPR influences option scores by conditioning decoder representations. To complement this contextual pathway with explicit visual--option matching, we introduce Visual Residual Decision (VRD). VRD directly matches VAR's anomaly queries with frozen option embeddings to compute a residual correction, independently of the decoder's fused hidden states. Specifically, we aggregate the anomaly queries into a compact visual prior vector:
\begin{equation}
    \mathbf{a}
    =
    \frac{1}{N_q}
    \sum_{i=1}^{N_q}
    \mathbf{A}_{i}
    \in \mathbb{R}^{d_q}.
    \label{eq:query_pooling}
\end{equation}

For each valid option $c_j$, let $X_j=(x_{j,1},\ldots,x_{j,L_j})$
denote its token sequence. Its textual embedding is computed using the frozen input embedding
layer $\mathcal{E}_{t}$ of the language model:
\begin{equation}
    \mathbf{c}_{j}
    =
    \frac{
        \sum_{t=1}^{L_j}
        m_{j,t}\mathcal{E}_{t}(x_{j,t})
    }{
        \sum_{t=1}^{L_j}m_{j,t}
    },
    \qquad j\in\mathcal{I},
    \label{eq:option_embedding}
\end{equation}
where $m_{j,t}$ is the token-validity mask and
$\mathbf{c}_{j} \in \mathbb{R}^{d_h}$.

VRD maps the direct visual prior and option embeddings into a shared
low-dimensional scoring space:
\begin{equation}
    \mathbf{v}
    =
    \mathbf{W}_{a}
    \operatorname{LN}_{a}(\mathbf{a}),
    \qquad
    \mathbf{k}_{j}
    =
    \mathbf{W}_{c}
    \operatorname{LN}_{c}(\mathbf{c}_{j}),
    \label{eq:ver_projection}
\end{equation}
where $\mathbf{v},\mathbf{k}_{j}\in\mathbb{R}^{d_s}$. The compatibility
between the visual anomaly prior and the $j$-th answer option is
then calculated using a scaled bilinear score:
\begin{equation}
    r_{j}^{\mathrm{VRD}}
    =
    \alpha_v
    \frac{
        \mathbf{v}^{\top}\mathbf{k}_{j}
    }{
        \sqrt{d_s}
    },
    \label{eq:ver_score}
\end{equation}
where $\alpha_v$ is a learnable scalar controlling the decision contribution from 
the direct visual prior. 

To preserve the original VLM prediction at initialization, $\mathbf{W}_{c}$ is initialized to
zero:
\begin{equation}
    \mathbf{W}_{c}^{(0)}=\mathbf{0}
    \quad\Longrightarrow\quad
    r_{j}^{\mathrm{VRD}}=0.
\end{equation}
This formulates $r_{j}^{\mathrm{VRD}}$ as a residual update, reducing perturbations to the pretrained VLM's predictions.

\subsection{Training and Inference}
To reduce optimization interference between decision correction and prefix adaptation, we train ViPDA in two stages. In the first stage, VPR is disabled, and VAR and VRD are jointly optimized while the original VLM logits remain unchanged:
\begin{equation}
o_j=s_j^{\mathrm{base}}+r_j^{\mathrm{VRD}}.
\end{equation}
Answer supervision updates the anomaly queries and visual--option matching together, encouraging VAR to retrieve cues that help distinguish the candidate answers. In the second stage, VAR and VRD are frozen, and only the VPR projector is optimized. This preserves the learned retrieval function and decision scorer while adapting how their shared visual priors enter decoder representations:
\begin{equation}
o_j=s_j^{\mathrm{base}}+r_j^{\mathrm{VRD}}+r_j^{\mathrm{VPR}}.
\end{equation}
VPR therefore complements the established visual residual by modifying the contextual representation used to predict the answer. During both stages, invalid options are masked, and the trainable modules are optimized using the standard cross-entropy loss:
\begin{equation}\mathcal{L}=-\log\frac{\exp(o_{j^{\star}})}{\sum_{i\in\mathcal{I}}\exp(o_i)},\end{equation}
where $j^{\star}\in\mathcal{I}$ is the ground-truth option index. Both stages keep the pretrained VLM frozen, including the visual encoder, token embeddings, language decoder, and LM head.

During inference, we randomly select one normal reference for each query image using an image-specific seed and append the fixed answer prefix \texttt{The answer is (} to the prompt. In a single VLM forward pass, VAR uses the encoded query and reference images to prepare anomaly
  queries, which VPR injects as visual prefixes at selected decoder layers. The frozen LM head scores the answer letters from the final prompt position. We add the VRD residual to obtain
  $o_j$ and return the valid option with the highest score.
\begin{table*}[!t]
\centering
\resizebox{\linewidth}{!}{
\begin{tabular}{lccc|cccc|cccc|cccc}
\toprule
\multirow{2}{*}{\textbf{VLM}} & \multicolumn{3}{c|}{\textbf{Baseline}} & \multicolumn{4}{c|}{\textbf{LoRA}} & \multicolumn{4}{c|}{\textbf{Prompt Tuning}} & \multicolumn{4}{c}{\textbf{ViPDA (Ours)}} \\
\cmidrule(lr){2-4}\cmidrule(lr){5-8}\cmidrule(lr){9-12}\cmidrule(l){13-16}
& \textbf{Det.} & \textbf{Cls.} & \textbf{Overall} & \textbf{\#Params} & \textbf{Det.} & \textbf{Cls.} & \textbf{Overall} & \textbf{\#Params} & \textbf{Det.} & \textbf{Cls.} & \textbf{Overall} & \textbf{\#Params} & \textbf{Det.} & \textbf{Cls.} & \textbf{Overall} \\
\midrule
Qwen2-VL & 73.72 & 57.83 & 67.56 & 0.737M & 79.27 & 66.36 & 74.26 & 0.742M & 82.34 & 72.35 & 78.46 & 0.742M & \textbf{83.07} & \textbf{76.27} & \textbf{80.43} \\
Qwen2.5-VL & 75.33 & 60.60 & 69.62 & 0.737M & 77.23 & 65.90 & 72.83 & 0.742M & 80.44 & 71.89 & 77.12 & 0.742M & \textbf{80.73} & \textbf{75.81} & \textbf{78.82} \\
Qwen3-VL & 78.39 & 62.44 & 72.21 & 0.885M & 78.25 & 63.82 & 72.65 & 0.647M & \textbf{82.04} & 72.58 & 78.37 & 0.648M & 81.85 & \textbf{74.88} & \textbf{79.15} \\
InternVL-2.5 & 69.05 & 54.61 & 63.45 & 0.885M & 73.72 & 73.73 & 73.73 & 0.639M & \textbf{77.81} & \textbf{75.12} & \textbf{76.76} & 0.639M & 75.91 & 73.27 & 74.89 \\
InternVL-3 & 74.01 & 58.29 & 67.92 & 0.737M & 75.62 & 65.90 & 71.85 & 0.573M & \textbf{83.80} & 73.73 & \textbf{79.89} & 0.573M & 81.75 & \textbf{76.96} & \textbf{79.89} \\
InternVL-3.5 & 72.70 & 54.61 & 65.68 & 0.885M & 73.58 & 71.66 & 72.83 & 0.639M & 75.77 & 64.52 & 71.40 & 0.639M & \textbf{78.25} & \textbf{75.35} & \textbf{77.12} \\
LLaVA-1.5 & 63.94 & 48.62 & 58.00 & 1.180M & 67.88 & 48.39 & 60.32 & 0.639M & 69.93 & \textbf{71.89} & 70.69 & 0.639M & \textbf{73.58} & 68.43 & \textbf{71.58} \\
LLaVA-OV & 66.86 & 60.83 & 64.52 & 0.903M & 74.45 & 68.43 & 72.12 & 0.581M & 80.44 & 75.12 & 78.37 & 0.582M & \textbf{81.61} & \textbf{78.80} & \textbf{80.52} \\
LLaVA-OV-2 & 64.82 & 60.14 & 63.00 & 0.885M & 81.31 & 72.58 & 77.93 & 0.844M & \textbf{84.53} & 74.19 & 80.52 & 0.842M & 83.94 & \textbf{77.19} & \textbf{81.32} \\
Pixtral & 70.36 & 56.68 & 65.06 & 1.032M & 72.55 & 58.76 & 67.20 & 0.773M & 62.77 & 47.00 & 56.66 & 0.772M & \textbf{78.39} & \textbf{77.88} & \textbf{78.19} \\
\midrule
\textbf{Mean (N=10)} & 70.92 & 57.47 & 65.70 & 0.887M & 75.39 & 65.55 & 71.57 & 0.682M & 77.99 & 69.84 & 74.82 & 0.682M & \textbf{79.91} & \textbf{75.48} & \textbf{78.19} \\
\bottomrule
\end{tabular}
}
\caption{In-domain VLM anomaly detection accuracy (\%) on AnomalyCoT. Det./Cls. denote anomaly detection/defect classification; Overall pools questions from both tasks. Bold accuracies indicate best or tied-best results within each row.}
\label{tab:in-domain}
\end{table*}
\begin{table*}[!t]
\centering
\resizebox{\linewidth}{!}{
\begin{tabular}{lcccc|cccc|cccc|cccc}
\toprule
\multirow{2}{*}{\textbf{VLM}} & \multicolumn{4}{c|}{\textbf{Baseline}} & \multicolumn{4}{c|}{\textbf{LoRA}} & \multicolumn{4}{c|}{\textbf{Prompt Tuning}} & \multicolumn{4}{c}{\textbf{ViPDA (Ours)}} \\
\cmidrule(lr){2-5}\cmidrule(lr){6-9}\cmidrule(lr){10-13}\cmidrule(l){14-17}
& \textbf{Det.} & \textbf{Cls.} & \textbf{Loc.} & \textbf{Overall} & \textbf{Det.} & \textbf{Cls.} & \textbf{Loc.} & \textbf{Overall} & \textbf{Det.} & \textbf{Cls.} & \textbf{Loc.} & \textbf{Overall} & \textbf{Det.} & \textbf{Cls.} & \textbf{Loc.} & \textbf{Overall} \\
\midrule
Qwen2-VL & 66.84 & 54.75 & 50.22 & 71.20 & 69.17 & 70.59 & 73.57 & 79.99 & \textbf{75.13} & 80.09 & 76.21 & 83.62 & 74.87 & \textbf{83.71} & \textbf{81.06} & \textbf{85.25} \\
Qwen2.5-VL & 66.32 & 58.82 & 50.66 & 71.58 & 69.95 & 71.95 & 74.01 & 80.86 & \textbf{74.09} & 79.19 & 78.41 & 83.30 & \textbf{74.09} & \textbf{81.90} & \textbf{82.38} & \textbf{84.44} \\
Qwen3-VL & 73.83 & 61.54 & 57.71 & 74.02 & 73.32 & 66.52 & 65.64 & 78.20 & 75.39 & \textbf{81.90} & 74.45 & \textbf{84.00} & \textbf{76.17} & 80.09 & \textbf{80.18} & 83.79 \\
InternVL-2.5 & 61.14 & 53.39 & 48.46 & 69.47 & 63.99 & 80.09 & 73.13 & 79.77 & 68.13 & 78.73 & 78.41 & 81.07 & \textbf{69.69} & \textbf{81.90} & \textbf{81.50} & \textbf{83.19} \\
InternVL-3 & 59.07 & 49.77 & 43.61 & 57.16 & 67.88 & 73.76 & 78.41 & 81.18 & \textbf{73.58} & \textbf{79.64} & 77.53 & \textbf{83.13} & 73.06 & 77.38 & \textbf{81.50} & 82.65 \\
InternVL-3.5 & 68.39 & 54.75 & 51.10 & 70.17 & \textbf{70.47} & 75.11 & 75.77 & 79.83 & 55.70 & 35.75 & 32.16 & 39.80 & 67.36 & \textbf{78.28} & \textbf{77.53} & \textbf{81.24} \\
LLaVA-1.5 & 60.62 & 40.72 & 38.77 & 56.78 & 61.40 & 47.51 & 47.14 & 60.90 & 61.40 & 72.85 & 70.04 & 75.16 & \textbf{66.32} & \textbf{79.19} & \textbf{74.89} & \textbf{79.45} \\
LLaVA-OV & 58.29 & 57.47 & 47.14 & 65.84 & \textbf{70.47} & 76.47 & 67.84 & 79.72 & 68.39 & 76.92 & 70.48 & 79.72 & 69.69 & \textbf{81.45} & \textbf{76.65} & \textbf{81.89} \\
LLaVA-OV-2 & 58.03 & 59.28 & 59.03 & 70.50 & 67.10 & 71.95 & 74.45 & 79.93 & \textbf{76.42} & 78.28 & 78.85 & 84.33 & 75.13 & \textbf{84.16} & \textbf{81.94} & \textbf{86.17} \\
Pixtral & 55.70 & 49.32 & 45.81 & 66.05 & 67.10 & 72.85 & 74.01 & 78.04 & 68.39 & 71.95 & 74.89 & 80.21 & \textbf{70.73} & \textbf{81.00} & \textbf{77.97} & \textbf{83.08} \\
\midrule
\textbf{Mean (N=10)} & 62.82 & 53.98 & 49.25 & 67.28 & 68.08 & 70.68 & 70.40 & 77.84 & 69.66 & 73.53 & 71.15 & 77.43 & \textbf{71.71} & \textbf{80.90} & \textbf{79.56} & \textbf{83.11} \\
\bottomrule
\end{tabular}
}
\caption{In-domain VLM anomaly detection accuracy (\%) on MMAD. Det./Cls./Loc. denote anomaly detection, defect classification, and defect localization. Overall pools questions across all seven tasks: the three shown plus defect description, defect analysis, object classification, and object analysis. Bold accuracies indicate best or tied-best results within each row.}
\label{tab:supp_mmad_indomain}
\end{table*}
\section{Experiments} 
\subsection{Experimental Setup}
\noindent\textbf{Benchmarks.}
We evaluate models on multiple-choice questions from MMAD and AnomalyCoT using paired normal-reference and query images. MMAD covers seven tasks. We adapt AnomalyCoT for anomaly detection and defect classification. With seed 42, a fixed 5\% of images form the test split, and 10,000 questions are sampled from the remaining images for training. The test sets contain 1,844 MMAD and 1,119 AnomalyCoT questions. In-domain adaptation uses all source datasets. Cross-domain adaptation on MMAD excludes GoodsAD from training and reports accuracy on seen sources and unseen GoodsAD. Cross-benchmark transfer reuses the MMAD in-domain adapters, which include GoodsAD in training, and evaluates AnomalyCoT without target fine-tuning. Overall accuracy pools all test questions.

\begin{table*}[t]
\centering
\resizebox{\linewidth}{!}{
\begin{tabular}{lccc|ccc|ccc|ccc}
\toprule
\multirow{2}{*}{\textbf{VLM}} & \multicolumn{3}{c|}{\textbf{Baseline}} & \multicolumn{3}{c|}{\textbf{LoRA}} & \multicolumn{3}{c|}{\textbf{Prompt Tuning}} & \multicolumn{3}{c}{\textbf{ViPDA (Ours)}} \\
\cmidrule(lr){2-4}\cmidrule(lr){5-7}\cmidrule(lr){8-10}\cmidrule(l){11-13}
& \textbf{Seen} & \textbf{Unseen} & \textbf{Overall} & \textbf{Seen} & \textbf{Unseen} & \textbf{Overall} & \textbf{Seen} & \textbf{Unseen} & \textbf{Overall} & \textbf{Seen} & \textbf{Unseen} & \textbf{Overall}  \\
\midrule
Qwen2-VL & 72.66 & 68.37 & 71.20 & 81.20 & 74.44 & 78.90 & 84.65 & 76.04 & 81.72 & \textbf{86.12} & \textbf{79.23} & \textbf{83.78} \\
Qwen2.5-VL & 73.65 & 67.57 & 71.58 & 80.95 & 74.92 & 78.90 & 85.63 & 75.72 & 82.27 & \textbf{87.36} & \textbf{77.64} & \textbf{84.06} \\
Qwen3-VL & 74.96 & 72.20 & 74.02 & 78.82 & 71.88 & 76.46 & \textbf{85.63} & \textbf{79.55} & \textbf{83.57} & 85.30 & 78.91 & 83.13 \\
InternVL-2.5 & 70.77 & 66.93 & 69.47 & 82.59 & 72.52 & 79.17 & 83.99 & 77.00 & 81.62 & \textbf{85.63} & \textbf{77.48} & \textbf{82.86} \\
InternVL-3 & 54.76 & 61.82 & 57.16 & 82.27 & 73.48 & 79.28 & 83.09 & \textbf{79.71} & 81.94 & \textbf{86.70} & 77.96 & \textbf{83.73} \\
InternVL-3.5 & 72.17 & 66.29 & 70.17 & 79.23 & 71.57 & 76.63 & 83.91 & \textbf{75.24} & \textbf{80.97} & \textbf{84.32} & 71.88 & 80.10 \\
LLaVA-1.5 & 54.52 & 61.18 & 56.78 & 59.11 & 62.94 & 60.41 & 76.85 & 68.04 & 73.86 & \textbf{80.13} & \textbf{70.13} & \textbf{76.74} \\
LLaVA-OV & 66.75 & 64.06 & 65.84 & 78.00 & 73.80 & 76.57 & 80.38 & 75.24 & 78.63 & \textbf{84.15} & \textbf{77.48} & \textbf{81.89} \\
LLaVA-OV-2 & 73.40 & 64.86 & 70.50 & 81.86 & 73.32 & 78.96 & 80.13 & 72.68 & 77.60 & \textbf{88.26} & \textbf{80.51} & \textbf{85.63} \\
Pixtral & 67.41 & 63.42 & 66.05 & 77.59 & 74.28 & 76.46 & 82.02 & 73.48 & 79.12 & \textbf{83.09} & \textbf{74.60} & \textbf{80.21} \\
\midrule
\textbf{Mean (N=10)} & 68.11 & 65.67 & 67.28 & 78.16 & 72.32 & 76.17 & 82.63 & 75.27 & 80.13 & \textbf{85.11} & \textbf{76.58} & \textbf{82.21} \\
\bottomrule
\end{tabular}
}
\caption{Cross-domain VLM anomaly detection accuracy (\%) on MMAD. Seen/Unseen cover test questions from training-source domains/held-out GoodsAD; Overall pools both groups across all seven MMAD tasks. Bold accuracies indicate best results.}
\label{tab:cross_domain}
\end{table*}
\noindent\textbf{VLM backbones.}
We evaluate ten VLMs with nominal sizes of 7B--12B. These include Qwen2-VL (7B)~\cite{Qwen2VL}, Qwen2.5-VL (7B)~\cite{bai2025qwen25vl}, Qwen3-VL (8B)~\cite{bai2025qwen3}, InternVL-2.5 (8B)~\cite{chen2024expanding}, InternVL-3 (8B)~\cite{zhu2025internvl3}, and InternVL-3.5 (8B)~\cite{wang2025internvl3}. We also use LLaVA-1.5 (7B)~\cite{liu2024improved}, LLaVA-OV (7B)~\cite{li2024llavaonevision}, \mbox{LLaVA-OV-2} (8B)~\cite{an2026llavaonevision2}, and Pixtral (12B)~\cite{agrawal2024pixtral}.

\noindent\textbf{Baselines.}
We compare ViPDA with frozen VLMs, LoRA~\cite{hu2022lora}, and Prompt Tuning~\cite{lester2021prompt}. Following \citet{chenganomalycot}, we apply LoRA with rank $r=12$ to the query, key, and value projections of the last four decoder layers. Prompt Tuning prepends learnable virtual-token embeddings to the input sequence and optimizes only these embeddings. Both methods keep the pretrained VLM weights frozen. All methods share data splits, task prompts, and preprocessing.

\noindent\textbf{Implementation Details.}
VAR uses a single-layer Q-former ($L_q=1$) with $N_q=16$ learnable queries, hidden dimension $d_q=64$, and four cross-attention heads. VPR applies LayerNorm and a shared linear projection from $d_q$ to the backbone hidden dimension $d_h$, replacing the reserved prefix states before decoder layers 0, 8, 16, and 24 (zero-indexed). VRD maps the averaged visual prior and option embeddings into a shared $d_s=64$ space. The option projection is zero-initialized, and the residual scale $\alpha_v$ is initialized to $0.5$. 
Training uses AdamW with weight decay $0.01$ and batch size 1. We use a learning rate of $5\times10^{-4}$ by default. 
\begin{table}[t]
\centering
\renewcommand{\arraystretch}{1.3}
\resizebox{\linewidth}{!}{
\begin{tabular}{l|cccc}
\toprule
\textbf{VLM} & \textbf{Baseline} & \textbf{LoRA} & \textbf{Prompt Tuning} & \textbf{ViPDA} \\
\midrule
Qwen2-VL & 73.72 & 76.20 & \textbf{78.69} & 78.10 \\
Qwen2.5-VL & 75.33 & 74.60 & \textbf{76.50} & 75.91 \\
Qwen3-VL & 78.39 & 77.52 & \textbf{80.15} & \textbf{80.15} \\
InternVL-2.5 & 69.05 & 69.49 & 71.97 & \textbf{73.72} \\
InternVL-3 & 74.01 & 71.24 & \textbf{77.23} & 76.93 \\
InternVL-3.5 & 72.70 & 71.24 & 52.99 & \textbf{74.31} \\
LLaVA-1.5 & 63.94 & 63.80 & 63.36 & \textbf{68.91} \\
LLaVA-OV & 66.86 & 75.47 & 69.34 & \textbf{77.23} \\
LLaVA-OV-2 & 64.82 & 77.66 & 78.54 & \textbf{79.85} \\
Pixtral & 70.36 & 74.45 & 75.47 & \textbf{75.58} \\
\midrule
\textbf{Mean (N=10)} & 70.92 & 73.17 & 72.42 & \textbf{76.07} \\
\bottomrule
\end{tabular}}
\caption{Cross-benchmark anomaly detection accuracy (\%) on AnomalyCoT using in-domain adapters trained on all MMAD source datasets without target-domain fine-tuning.}
\label{tab:mmad_to_acot}
\end{table}
\subsection{In-Domain AD Comparison}
Tables~\ref{tab:in-domain} and~\ref{tab:supp_mmad_indomain} report in-domain results on AnomalyCoT and MMAD, respectively. On AnomalyCoT, ViPDA achieves the best or tied-best overall accuracy on nine of ten backbones, averaging 78.19\% compared with 71.57\% for LoRA and 74.82\% for Prompt Tuning. ViPDA attains mean detection and classification accuracies of 79.91\% and 75.48\%, respectively. Its classification gain over the frozen baseline is 18.02 points, about twice the 8.99-point gain in detection. The comparison with Prompt Tuning shows the same pattern: ViPDA leads by 5.64 points in classification and 1.92 points in detection at a matched mean parameter budget.

On MMAD, ViPDA reaches 83.11\% mean overall accuracy, exceeding LoRA (77.84\%) and Prompt Tuning (77.43\%). It ranks first overall on eight of ten backbones and attains the highest mean accuracy on each reported task. The localization advantage holds across all ten backbones, with a mean accuracy of 79.56\%, compared with 70.40\% for LoRA and 71.15\% for Prompt Tuning. Relative to the frozen baseline, ViPDA improves classification by 26.92 points and localization by 30.31 points, showing that the gains extend to identifying defect types and locating them in the image.

The results on both benchmarks suggest that visual-prior routing is particularly helpful for decisions that depend on fine-grained evidence. VAR summarizes deviations from a normal reference, VPR makes these cues accessible to the decoder, and VRD uses them to score candidate answers. This design achieves the observed gains with an average of 0.682M trainable parameters, matching Prompt Tuning and using approximately 23\% fewer parameters than LoRA. These gains show that a small adaptation budget can improve how frozen VLMs recognize and localize defects.

\begin{table*}[t]
\centering
\setlength{\tabcolsep}{10pt}
\resizebox{\textwidth}{!}{
\begin{tabular}{lcccccccc}
\toprule
& \multicolumn{2}{c}{Evidence Source}
& \multicolumn{2}{c}{Adaptation Position}
& \multirow{2}{*}{\makecell{Trainable\\Params.}}
& \multicolumn{3}{c}{MMAD} \\ 
\cmidrule(lr){2-3}
\cmidrule(lr){4-5}
\cmidrule(lr){7-9}
Method
& Lang. & Vis.
& Reasoning & Decision
&
& Seen & Unseen & Overall \\
\midrule

Frozen VLM
& -- & --
& -- & --
& 0
& 73.65 & 67.57 & 71.58 \\

\midrule



LS-OCR
& \cmark & --
& -- & \cmark
& 0.745M
& 85.88 & 74.60 & 82.05 \\

GAP + VRD
& -- & \cmark
& -- & \cmark
& 0.241M
& 85.30 & 76.84 & 82.43 \\

VAR + VPR
& -- & \cmark
& \cmark & --
& 0.501M
& 85.06 & 77.32 & 82.43 \\
VAR + VRD
& -- & \cmark
& -- & \cmark
& 0.512M
& 85.88 & 77.16 & 82.92 \\

\rowcolor{gray!15}
\textbf{VAR  + VRD + VPR (Ours)}
& -- & \cmark
& \cmark & \cmark
& 0.742M & \textbf{87.36} & \textbf{77.64} & \textbf{84.06} \\
\bottomrule
\end{tabular}}
\caption{Ablation study on cross-domain MMAD with Qwen2.5-VL. \textit{Lang.}/\textit{Vis.} denote language-space/visual-prior evidence.}
\label{tab:adaptation_position}
\end{table*}
\subsection{Cross-Domain AD Comparison}
ViPDA achieves the best mean performance when transferring to unseen GoodsAD, as shown in Table~\ref{tab:cross_domain}. Its mean unseen accuracy of 76.58\% exceeds LoRA and Prompt Tuning by 4.27 and 1.31 points, respectively. ViPDA reaches the highest mean overall accuracy of 82.21\%, with the best or tied-best results on eight of ten backbones. Mean seen accuracy also reaches 85.11\%, supporting effective source adaptation. ViPDA's gains on both seen and unseen sources suggest that explicitly routing visual anomaly priors helps adapt frozen VLMs while retaining transferable anomaly cues.
\begin{figure}[t]
 \centering
        \includegraphics[width=0.9\linewidth]{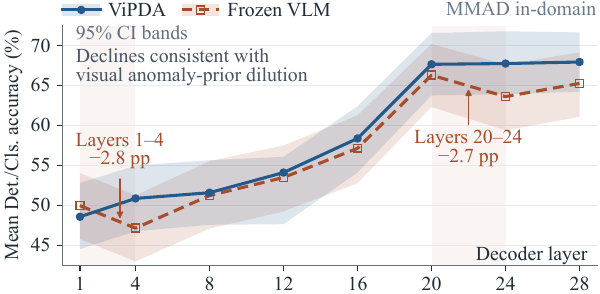}
        \caption{ViPDA improves access to anomaly cues in deeper decoder layers. On MMAD in-domain, linear probes use answer-position states from frozen and ViPDA-adapted Qwen2.5-VL-7B. Curves average detection and classification accuracies, with 95\% image-bootstrap confidence bands.}
        \label{fig:analysis}
\end{figure}
\begin{figure}[t]
\centering
\includegraphics[width=\linewidth]{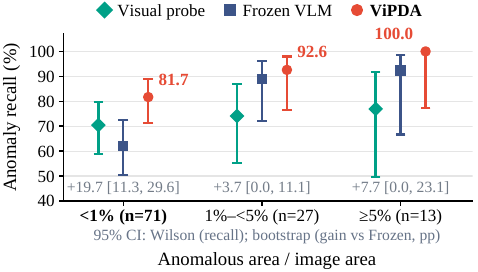}
\caption{ViPDA improves small-anomaly recall on 111 masked MVTec-AD/VisA anomalies in MMAD (in-domain Qwen2.5-VL). The visual probe uses token-averaged absolute query--reference differences from the frozen projector.}
\label{fig:small_anomalies}
\end{figure}
\subsection{Cross-Benchmark AD Comparison}
ViPDA retains its advantage when transferred from MMAD to AnomalyCoT without target fine-tuning. Using the same adapters as in the MMAD in-domain evaluation, it achieves 76.07\% mean detection accuracy, compared with 73.17\% for LoRA and 72.42\% for Prompt Tuning as shown in Table~\ref{tab:mmad_to_acot}. The 5.15-point mean improvement over the frozen baseline is accompanied by gains on all ten backbones and best or tied-best results on seven. The gains on AnomalyCoT without target fine-tuning suggest that ViPDA's visual-prior routing generalizes beyond the benchmark used for adaptation.
\subsection{Ablation Study}
\textbf{Adaptation Position and VAR.}
Table~\ref{tab:adaptation_position} examines how the evidence source and aggregation strategy affect decision adaptation. Language-space option-conditioned residual correction (LS-OCR) achieves 82.05\% overall accuracy. With visual evidence, global average pooling (GAP) combined with VRD achieves 82.43\% accuracy with only 0.241M trainable parameters, compared with 0.745M for LS-OCR. Replacing GAP with VAR further improves overall accuracy to 82.92\% and unseen accuracy from 76.84\% to 77.16\%. These gains suggest that learned queries capture informative anomaly cues before option matching, highlighting the benefits of adaptively retrieving visual priors from reference-conditioned features for decision correction.

\noindent\textbf{Ablation of Visual Prior Routing.}
The two routing paths provide complementary benefits at different stages of prediction. VAR+VRD and VAR+VPR reach 82.92\% and 82.43\% overall accuracy, respectively; combining them yields 84.06\%, improving by 1.14 and 1.63 points over the individual paths. The combined model also performs best on both seen and unseen sources, supporting the value of dual-path guidance for source adaptation and transfer to GoodsAD. VRD calibrates final option scores through visual--option compatibility, while VPR shapes the decoder representations used to predict the answer. On MMAD in-domain Qwen2.5-VL, linear probes show improved performance in deeper decoder layers as shown in Figure~\ref{fig:analysis}, and the anomaly-size analysis shows higher recall for small anomalies as shown in Figure~\ref{fig:small_anomalies}. These diagnostics are consistent with explicit visual-prior routing improving access to subtle anomaly cues during reasoning and answer selection.
\begin{table}[t]
\centering
\renewcommand{\arraystretch}{1.2}
\resizebox{\linewidth}{!}{
\begin{tabular}{lcccc}
\toprule
\textbf{Method / Config} &
\textbf{\#Params} &
\textbf{Seen} &
\textbf{Overall} &
\textbf{Latency (s)} \\
\midrule
Prompt Tuning & 0.74M & 85.63 & 82.27 & 0.60 \\
LoRA $r=8$ & 0.49M & 80.71  & 79.12 & $0.53$ \\
LoRA $r=12$ & 0.74M & 80.95  & 78.90 & $0.53$ \\
LoRA $r=32$ & 1.97M & 81.44  & 79.39 & $0.54$ \\
\textbf{ViPDA} & 0.74M & \textbf{87.36}& \textbf{84.06} & \textbf{0.43} \\
\bottomrule
\end{tabular}}
\caption{Accuracy (\%) and efficiency analysis on Qwen2.5-VL under MMAD cross-domain adaptation. Latency measures model inference. Bold values indicate best results.}
\label{tab:efficiency}
\end{table}

\noindent\textbf{Efficiency Comparison.}
ViPDA offers a favorable accuracy--efficiency trade-off under MMAD cross-domain adaptation on Qwen2.5-VL as shown in Table~\ref{tab:efficiency}. At the matched 0.74M parameter budget, it achieves 84.06\% overall accuracy, exceeding LoRA ($r=12$) and Prompt Tuning by 5.16 and 1.79 points, respectively. Increasing the LoRA rank to 32 requires 1.97M parameters but yields 79.39\% accuracy, showing limited returns from additional adapter capacity. ViPDA also achieves the lowest reported model-inference latency of 0.43\,s per question, compared with 0.53\,s for LoRA ($r=12$) and 0.60\,s for Prompt Tuning, excluding image preprocessing. Together, these results support targeted visual-prior retrieval and routing for efficient adaptation of frozen VLMs.
\section{Conclusion}
In this work, we introduced ViPDA to mitigate visual anomaly-prior dilution in frozen VLMs. VAR retrieves anomaly cues by comparing each query image with a normal reference. ViPDA then injects these cues into selected decoder layers through VPR and calibrates decision-making through VRD. Across 10 VLMs evaluated on MMAD and AnomalyCoT, ViPDA achieves higher mean accuracy than LoRA and Prompt Tuning in the in-domain, cross-domain, and cross-benchmark settings, using an average of 0.682M trainable parameters. By explicitly routing subtle visual cues, ViPDA offers a parameter-efficient way to adapt frozen VLMs for industrial inspection, where decisions often hinge on detecting small or localized defects.
\section*{Acknowledgements}
This work is funded by the National Natural Science Foundation of China (Grant Nos. 62372223, U24A20330, and 62406135), Natural Science Foundation of Jiangsu Province: BK20241198, the Key R\&D Program of Xinjiang Uygur Autonomous Region (Grant No. 2025B03043-1), and Fundamental and Interdisciplinary Disciplines Breakthrough Plan of the Ministry of Education of China (No. JYB2025XDXM118). 
\bibliography{aaai2027}

\twocolumn[%
\begin{minipage}{\textwidth}
\centering
\resizebox{\textwidth}{!}{
  \setlength{\tabcolsep}{14pt}
\begin{tabular}{llrrrr}
\toprule
\textbf{Category} & \textbf{Entry}
& \multicolumn{2}{c}{\textbf{Converted AnomalyCoT}}
& \multicolumn{2}{c}{\textbf{MMAD}} \\
\cmidrule(lr){3-4}\cmidrule(lr){5-6}
& & \textbf{Count} & \textbf{Share (\%)}
& \textbf{Count} & \textbf{Share (\%)} \\
\midrule

\multirow{4}{*}{Overall}
& Image entries             & 14,340 & 100.00 & 8,366  & 100.00 \\
& Multiple-choice questions & 23,454 & 100.00 & 39,670 & 100.00 \\
& Questions per image       & 1.64   & --     & 4.74   & --     \\
& Images with detection labels
                            & 14,340 & 100.00 & 8,297  & 99.18  \\
\midrule

\multirow{2}{*}{Detection label}
& Normal                    & 5,226  & 36.44  & 3,254  & 39.22 \\
& Anomalous                 & 9,114  & 63.56  & 5,043  & 60.78 \\
\midrule

\multirow{9}{*}{Image source}
& GoodsAD                   & 2,962  & 20.66  & 2,968  & 35.48 \\
& VisA                      & 2,381  & 16.60  & 2,141  & 25.59 \\
& MVTec-LOCO                & 1,427  & 9.95   & 1,566  & 18.72 \\
& MVTec AD                  & 2,906  & 20.26  & 21     & 0.25  \\
& DS-MVTec                  & --     & --     & 1,670  & 19.96 \\
& road                      & 2,247  & 15.67  & --     & --    \\
& MSD                       & 1,220  & 8.51   & --     & --    \\
& Defect Spectrum           & 1,197  & 8.35   & --     & --    \\
& \textbf{Total}            & \textbf{14,340} & \textbf{100.00}
                            & \textbf{8,366}  & \textbf{100.00} \\
\midrule

\multirow{9}{*}{Task}
& Anomaly Detection         & 14,340 & 61.14  & 8,297 & 20.92 \\
& Anomaly Classification     & 9,114  & 38.86  & 4,688 & 11.82 \\
& Anomaly Localization       & --     & --     & 4,878 & 12.30 \\
& Anomaly Description        & --     & --     & 4,710 & 11.87 \\
& Anomaly Analysis           & --     & --     & 4,782 & 12.05 \\
& Object Classification     & --     & --     & 3,155 & 7.95  \\
& Object Structure          & --     & --     & 3,052 & 7.69  \\
& Object Details            & --     & --     & 3,024 & 7.62  \\
& Object Analysis           & --     & --     & 3,084 & 7.77  \\
\midrule

\multirow{2}{*}{Answer format}
& Two-option questions     & 14,340 & 61.14  & 8,272  & 20.85 \\
& Four-option questions    & 9,114  & 38.86  & 31,398 & 79.15 \\
\midrule

\multirow{2}{*}{In-domain split}
& Training questions (sampled) & 10,000 & --   & 10,000 & -- \\
& Test questions               & 1,119  & --   & 1,844  & -- \\
\midrule

\multirow{2}{*}{Cross-domain split}
& Training questions (excluding GoodsAD) & -- & -- & 10,000 & -- \\
& Test questions (seen / unseen)        & -- & -- & 1,218 / 626 & -- \\
\midrule

\multirow{2}{*}{Cross-benchmark split}
& Source training questions (reused)   & --  & -- & 10,000 & -- \\
& Target detection questions scored    & 685 & -- & --     & -- \\
\bottomrule
\end{tabular}
}
\captionof{table}{Dataset statistics and experimental splits. Cross-domain evaluation
uses the same 1,844 MMAD test questions, with GoodsAD as the unseen source.
Cross-benchmark evaluation reuses the MMAD in-domain adapters and scores
detection questions from the AnomalyCoT test split. Source shares use all
images. Label shares use the 14,340 AnomalyCoT and 8,297 MMAD images with
detection labels. Task and format shares use all questions. For evaluation,
MMAD's Object Analysis includes Object Structure and Object Details.}
\label{tab:dataset_statistics}
\end{minipage}
\vspace{1em}
]
\section{Benchmark Details}
\label{sec:supp_dataset_conversion}
\paragraph{Dataset.}
We convert AnomalyCoT~\cite{chenganomalycot} to the MMAD~\cite{jiangmmad}
schema. The converted data include GoodsAD~\cite{zhang2024pku_GoodsAD},
MVTec AD~\cite{Bergmann_2019_CVPR_MVTecAD},
MVTec LOCO AD~\cite{bergmann2022beyond_MVTecLOCO},
VisA~\cite{zou2022spot_VisA}, Defect Spectrum~\cite{yang2025defectspectrum},
and the road and MSD subsets. For each AnomalyCoT sample, we parse the
question, the five candidate answers (A--E), and the answer letter from the
assistant response.
We identify the option denoting a normal sample, such as ``no anomaly'' or
``normal'', and label the image as anomalous if its ground-truth answer
selects an anomaly. For each retained image, we generate the binary question
``\textit{Is there any anomaly in the object?}'' with ``Yes'' and ``No'' as
options. The image path determines their order. For each anomalous image,
we also ask ``\textit{There is an anomaly in the object. What is the type of
the anomaly?}'' We remove the normal option, relabel the four remaining
options A--D, and remap the correct answer. Thus, normal images are paired
with a detection question, and anomalous images are paired with both
detection and classification questions.

Each converted entry stores the query path, questions, and normal-reference
candidates. We build the random-reference bank from the original AnomalyCoT
training annotations before applying the experimental image-level split.
We match candidates by dataset and object category, with dataset-level
pools for road and MSD, and deterministically sample up to eight per query.
We also retain explicitly paired normal references where available.
During loading, we cap the long edge of each image at the backbone-specific
limit and preserve its aspect ratio.
Table~\ref{tab:dataset_statistics} compares the converted AnomalyCoT data with
the original MMAD data. The converted data contain more images and cover a
broader set of industrial sources, while MMAD provides substantially denser
and more diverse question annotations per image.
\paragraph{Unified Input Prompt.}
For each evaluation example, all methods receive the same inspection
instructions, question, and answer options. The normal reference image
precedes the query image, and the option order is fixed across methods.
This shared prompt keeps the task wording and input order consistent
across comparisons. The template below shows the system and user messages.

\vspace{4mm}
\noindent\begin{minipage}{\linewidth}
\begin{promptbox}
\small
\role{SYSTEM}\\[-0.1em]
You are an expert industrial anomaly detection AI.\\
Analyze the images carefully and answer the multiple-choice question.\\
State your answer starting with \texttt{The answer is (X)}.

\vspace{0.5em}
\role{USER}\\[-0.1em]
\texttt{[Reference image]}\\
\texttt{[Query image]}\\[0.2em]
Image 1 is a normal (anomaly-free) reference sample.\\
Image 2 is the query sample to inspect.\\
Compare Image 1 and Image 2 carefully.\\[0.2em]
\texttt{\{question\}}\\
\texttt{(A) \{option A\}}\\
\texttt{(B) \{option B\}}\\
\texttt{\ldots}
\end{promptbox}
\end{minipage}

\vspace{2mm}
\section{Limitations}
\label{sec:scope_limitations}

ViPDA uses a normal reference to establish the expected appearance of the
object, as in related reference-based methods~\cite{zhu2024toward,yao2024resad,jiang2026ad}.
This requires storing normal images and encoding an additional image at
inference time. Differences in viewpoint, illumination, or normal texture
can also contribute to the reference--query feature differences. Because each
prediction uses a single reference, the selected image may capture only
part of the normal appearance variation within an object category.
The multiple-choice protocol limits the spatial precision that the
evaluation can establish. In MMAD, localization questions use predefined
spatial descriptions, so the score measures whether the model identifies
the correct region at the granularity of the supplied options. A correct
answer can therefore leave the anomaly boundary or extent unresolved.
Applications that require measuring anomaly extent need separate
validation against pixel-level annotations.
\section{Visualizations}
\subsection{Detection Case Studies}
\begin{figure}[!htbp]
\centering
\includegraphics[width=0.95\linewidth]{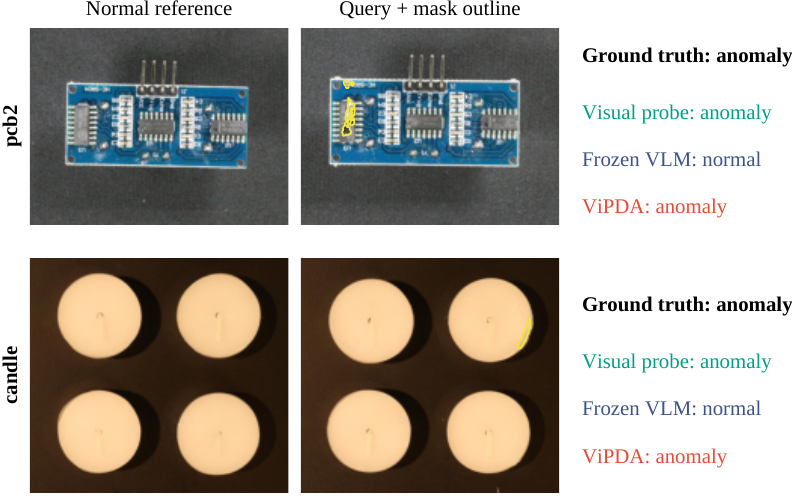}
\caption{Two anomalies detected by the visual probe and ViPDA but
missed by the frozen VLM.}
\label{fig:motivation_cases}
\end{figure}

Figure~\ref{fig:motivation_cases} shows two VisA anomalies that the visual
probe and ViPDA detect and the frozen VLM misses. Among masked cases
with this prediction pattern, we choose examples from distinct categories
whose anomaly area fractions are closest to the median. The contours
mark the verified masks. All three predictions use unmasked query images.
Both VLMs score the same options, and the visual probe uses token-averaged
absolute differences from the frozen visual projector. These cases illustrate
how ViPDA draws on cues already present in frozen visual features to detect anomalies correctly.

\subsection{Visual Encoder and Decoder Activations}
\begin{figure}[!b]
\centering
\includegraphics[width=0.95\linewidth]{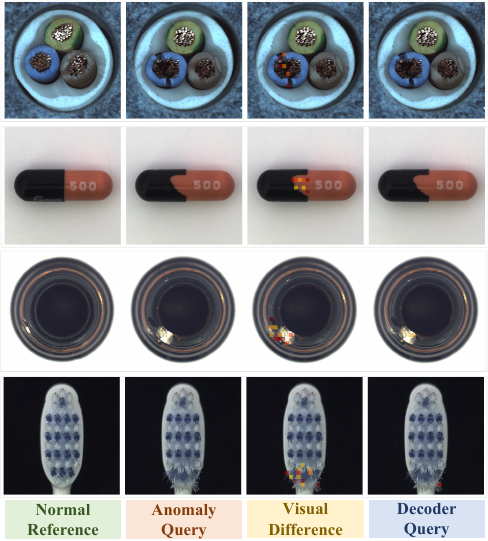}
\caption{Localized anomaly cues are more salient in the visual differences
than in the final decoder activations.}
\label{fig:supp_visual_examples}
\end{figure}

\begin{figure*}[p]
\centering
\includegraphics[width=\linewidth]{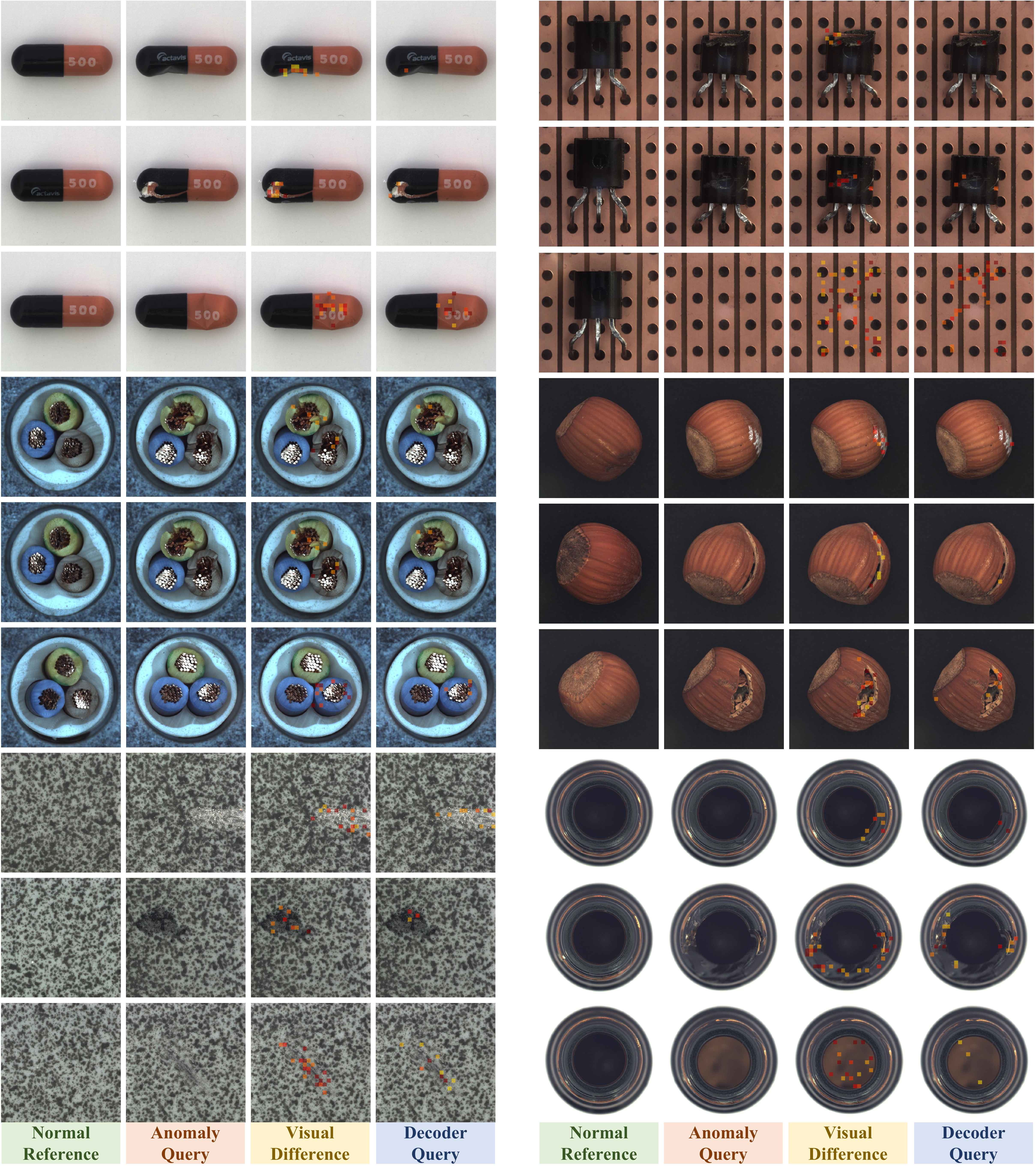}
\caption{Further examples of anomaly-prior dilution across object categories
and anomaly types.}
\label{fig:example}
\end{figure*}

Figures~\ref{fig:supp_visual_examples} and~\ref{fig:example} compare
visual differences with decoder activations in frozen Qwen2.5-VL.
Given a normal reference and an anomalous query, we prompt the model
with ``\textit{Is there any anomaly in the object?}''
\textit{Visual Difference} measures token-wise discrepancies between
the frozen vision-encoder features of the reference and query.
\textit{Decoder Query} shows activations at the query image-token positions
in the final decoder layer. Both overlays apply a top-10\% response cutoff
and show only tokens within the ground-truth anomaly mask.

The fixed percentile highlights the spatial distribution of the strongest
responses in each map. In these examples, visual differences concentrate
on the affected surface, while final-layer decoder responses are less
localized within the anomaly region. This spatial comparison
complements the linear probes, which measure how readily the anomaly
label can be recovered from each representation across images.

\end{document}